\documentclass[11pt]{article}
\usepackage{amsmath,amssymb,amsthm,graphicx}
\usepackage[margin=1in]{geometry}
\usepackage[numbers,sort&compress]{natbib}
\usepackage{hyperref}
\usepackage[section]{placeins}
\usepackage[T1]{fontenc}
\usepackage{url}
\newtheorem{proposition}{Proposition}
\title{AI as Additional Intelligence: A Measurable Standard for Human Augmentation}
\author{
    B M Anisuzzaman\\
    \small George Mason University\\
    \small Fairfax, Virginia, USA\\
    \small \href{mailto:banisuzz@gmu.edu}
    {banisuzz@gmu.edu}
}
\date{December 14, 2026}
\theoremstyle{definition}
\newtheorem{definition}{Definition}
\begin{document}
\maketitle
\begin{abstract}
Artificial intelligence can extend human intelligence, but observed performance gains need not reveal the mechanisms that produce them. We propose reading AI as Additional Intelligence and define it as a signed, human-relative quantity: the expected improvement of human--AI performance over human performance. Additional Intelligence is distinct from strict complementarity, which requires exceeding the better standalone comparator, and from feasible structural complementarity, one mechanism that can produce it. A binary requirement-assignment model separates competence, coordination feasibility and execution. We derive sharp identification bounds from paired outcomes and show how independently justified restrictions on execution reliability and standalone-failure ambiguity narrow them; without such restrictions, outcome data alone cannot establish the structural mechanism. A secondary analysis of 3,000 chess trials from 100 participants finds 16.00 percentage points of Additional Intelligence over pre-advice decisions (participant-stratified bootstrap interval: 14.13--17.93), comprising 20.63 points of corrections and 4.63 points of lost correct decisions. Final accuracy falls well below high-quality advice, but point estimates exceed both comparators when advice quality is low (one of two intervals excludes zero), so the sign of strict complementarity depends on the advice schedule. These observations illustrate the measurement distinctions rather than validate the latent model or establish causal effects. Because Additional Intelligence can be negative, the framework treats it as a standard that AI must meet rather than a property it possesses, assessed alongside risk, agency and subsequent unaided capability.
\end{abstract}
\section{Introduction}
Human beings have long developed instruments that extend their capacity to observe, remember, calculate and act. The development of artificial intelligence (AI) raises a related but distinct question: under what conditions does a computational system contribute additional functional capability to human intelligence? The historical precedent for this question is explicit. Licklider's account of human--computer symbiosis distinguished cooperation from mechanical extension and automation, and identified differences in capability and the difficulties of integrating them \cite{licklider1960}. Engelbart treated the human and the means of intellectual augmentation as a system whose performance could be improved \cite{engelbart1962}. These accounts motivate rather than establish the effectiveness of contemporary AI assistance.

We propose reading AI as \emph{Additional Intelligence}: a system earns the description to the extent that it measurably adds to human performance on a specified task, without unacceptable risk, loss of agency or decline in subsequent unaided capability. The proposal is a standard for evaluation rather than a replacement for the established technical term or a claim about the ontology of intelligence. Because the human-relative gain can be negative, Additional Intelligence is something AI must demonstrate rather than something it possesses. The standard is human-centered: the objective is to extend human capabilities in pursuit of human purposes, with responsibility retained by the relevant people and institutions. Complementarity denotes one possible mechanism of augmentation, not equality of intelligence, authority or capability. Replacement and augmentation are not mutually exclusive descriptions: a system may automate a component of a task while augmenting the performance of the person responsible for the larger task.

Our comparative analysis considers grounding, memory, uncertainty monitoring, sustained performance, social cognition and prediction, with development treated as a longitudinal outcome. The six capability families organize candidate task requirements rather than establish a validated measurement scale. Differences in biological and computational mechanisms motivate hypotheses about complementary capabilities, but neither mechanistic dissimilarity nor a distance between capability profiles guarantees successful cooperation. The mathematical analysis separates coverage of task requirements from feasible allocation and realized performance. Existing research distinguishes improvement relative to human performance from improvement relative to the stronger standalone system \cite{donahue2022,hemmer2025,vaccaro2024}; we retain this distinction throughout.

This paper makes four contributions. First, we define Additional Intelligence as a signed, human-relative quantity and formulate it as a measurable standard that combines performance gain with constraints on risk, agency and development. Second, we formalize a requirement-assignment model separating competence coverage, coordination feasibility and execution. Third, we derive sharp identified sets for feasible structural complementarity under progressively stronger measurement restrictions. Fourth, we reanalyze 3,000 chess trials, decomposing Additional Intelligence into corrections and losses and showing how aggregation across advice regimes changes the assessment of complementary performance.

\section{Related work and comparative foundations}
\label{sec:human}\label{sec:computational}
Biological and computational mechanisms differ, but functional comparisons require common task outcomes and specified operating conditions. We distinguish six candidate capability families from longitudinal development. These families organize measurement rather than constitute a validated taxonomy.
\paragraph{Grounding and prediction.} Human visual--haptic integration approximated maximum-likelihood cue integration in a specified estimation task \cite{ErnstBanks2002}. Predictive processing proposes testable cortical mechanisms \cite{Keller2018}. Computational systems can integrate sensor observations and action interfaces, as illustrated by PaLM-E \cite{Driess2023}; sequence prediction can also support internal state representations in restricted environments \cite{li2023world}. Neither architecture alone establishes competence in causal inference: observational and interventional distributions require distinct identifying assumptions \cite{pearl2009causal,scholkopf2021causal}. Measure information access, prediction and intervention separately.
\paragraph{Memory and learning.} Complementary learning systems theory distinguishes rapid episodic acquisition and gradual structured learning, with important qualifications \cite{Kumaran2016}. Computational parameters, context and retrieval provide different information-access mechanisms. Relevant information can be poorly utilized in long contexts \cite{Liu2024}. In-context estimation can occur without persistent parameter changes \cite{Akyurek2023}. Measure retention, retrieval, provenance and transfer rather than assuming mechanistic equivalence.
\paragraph{Uncertainty monitoring and sustained performance.} Calibration, discrimination and accuracy are distinct \cite{FlemingLau2014}. For correctness $Y$ and confidence $Q$, calibration requires $E[Y\mid Q]=Q$ almost surely. Monitoring may support deferral, but allocation requires evidence of relative competence. Sustained performance should be evaluated under specified workloads, including recovery, resource limits and verification burden. Biological fatigue and computational failures need not share a mechanism to permit functional comparison.
\paragraph{Social cognition.} Comparative social-inference tests reveal task-dependent performance and response biases \cite{Strachan2024}. Behavioral scores do not identify subjective experience or underlying mechanisms. Coordination and social inference should be evaluated against explicit task requirements.
\paragraph{Development.} Subsequent unaided capability is a longitudinal outcome, distinct from immediate competence or assisted performance. The six capability families above (grounding, prediction, memory, uncertainty monitoring, sustained performance and social cognition) may overlap and require independent operational validation. Development can change any of these capabilities over time. The formal model below requires independently specified task requirements and competence thresholds, not numerical scores on a universal cognitive scale.

\subsection{Relation to outcome-level complementarity}
In the notation of Section~\ref{sec:model}, for binary loss $l_s=1-C_s$, the collaborative potential of Hemmer et al.\ \cite[Eq.~(6)]{hemmer2025} is $\mathbb E[1-M]$, and their total potential and realized effect (Eqs.~(3), (8)) are respectively $1-\max(\mathbb E[C_H],\mathbb E[C_A])$ and $G_{\rm pop}$.  The narrower question is how much of the collaborative potential is feasible under the specified requirement-assignment model. The bound $\mathbb E[SF]\leq\mathbb E[1-M]$ answers this question only under the stated assumptions.

Requirement assignment draws on established multi-agent task-allocation research \cite[Sec.~1.1]{gerkey2004}. Human--AI allocation models also distinguish complementarity within and between tasks and consider resource constraints \cite[Abstract and Sec.~1]{fugener2026}. Our question is narrower: what can observed standalone and collaborative outcomes identify about feasible requirement-level complementarity when competence profiles and coordination feasibility are unobserved?

Gonzalez et al.\ \cite{gonzalez2026} integrate cognitive functions, allocation and governance; Gonzalez and Malloy \cite{gonzalezmalloy2026} discuss cognitive and machine AI integration. Additional Intelligence also relates to earlier reframings. Engelbart's intelligence augmentation \cite{engelbart1962} and Ashby's intelligence amplification \cite{ashby1956} describe the goal of extending human capability, and \emph{augmented intelligence} has been adopted as an alternative label for AI in clinical policy \cite{ama2018}. These terms name an aspiration. Here, Additional Intelligence is defined as a signed, measurable quantity combined with explicit constraints (Definition~\ref{def:ai-standard}), so whether a system qualifies is an empirical question.

\subsection{Productivity and performance}
In a staggered deployment involving 5,172 customer-support agents, Brynjolfsson et al.\ reported a 15\% average increase in issues resolved per hour, with heterogeneous effects by experience and skill \cite{brynjolfsson2025}. This does not identify the proposed capability families as mediators. In patent examination, Choudhury et al. reported evidence that domain expertise mitigated bias associated with incomplete machine-learning inputs \cite{choudhury2020}. Information availability and expertise are therefore competing explanations that a structural model must address.
\subsection{Teaming and reliance}
A meta-analysis of 106 experimental studies and 370 effect sizes found positive human-relative augmentation but negative average synergy relative to the better standalone system ($g=-0.23$, 95\% CI $[-0.39,-0.07]$) \cite{vaccaro2024}. These pooled estimates do not imply that every task benefits from assistance or that no task exhibits synergy. In a clinical advice experiment, inaccurate advice reduced diagnostic accuracy regardless of whether it was labeled human or AI; the advice itself was expert-generated \cite{gaube2021}. These observations motivate evaluation of advice quality and integration rather than assuming that reliance errors arise uniquely from AI or from metacognitive miscalibration.
In the image-classification experiment of Hemmer et al.\ \cite{hemmer2025}, the overall complementarity effect was positive in both AI conditions, whereas its collaborative component was negative in both. Overall performance gains therefore need not imply a positive collaborative component under their decomposition. This evidence does not measure the requirement-level feasibility variable introduced here.

Learning-to-defer methods jointly learn prediction and referral to a downstream expert \cite{mozannar2020}. Complementary team performance above the better individual comparator is established in prior human--AI experiments \cite{bansal2021}; Bayesian combinations of human and machine predictions also account for their different confidence representations \cite{steyvers2022}. The present analysis instead concerns identification of latent requirement-level feasibility from observed outcomes.

\section{Mathematical model}\label{sec:model}
\label{sec:framework}
We distinguish the potential to combine capabilities, the feasibility of implementing that combination, and the performance actually realized. Additional Intelligence is used here as a human-relative research construct, not as an assertion that artificial intelligence necessarily benefits humans. Existing formal accounts distinguish complementarity from standalone performance and identify limits on combining decisions \cite{donahue2022,hemmer2025}. The following restricted model considers the assignment of requirements within a task rather than the selection of complete decisions across tasks. 

\subsection{Requirements and capability coverage}
For a task $t$, let $i=1,\ldots,m$ index a finite, nonempty set of requirements. For system $s\in\{H,A\}$, let $q_{s,i}(t)=\mathbf{1}[\phi_{s,i}(t)\ge d_i(t)]$, where capability and threshold are comparable within dimension $i$. No common cardinal scale across dimensions is assumed. The six capability families in Section~\ref{sec:human} require independent operational validation; they are not assigned numerical scores here.
Define $C_s=\prod_i q_{s,i}$ and $C_{\cup}=\prod_i\max(q_{H,i},q_{A,i})$. Partition the requirements into $\mathcal O_H,\mathcal O_A,\mathcal O_{HA},\mathcal N$, corresponding respectively to pairs $(1,0),(0,1),(1,1),(0,0)$. Both standalone systems lack complete coverage if and only if $\mathcal N\ne\varnothing$ or both exclusive sets are nonempty. Define $S=C_{\cup}(1-C_H)(1-C_A)$.
\begin{proposition}
$S=1$ if and only if $\mathcal N=\varnothing$, $\mathcal O_H\ne\varnothing$ and $\mathcal O_A\ne\varnothing$.
\end{proposition}
\begin{proof}
Coverage is equivalent to absence of shared deficits. Conditional on coverage, incomplete human coverage is equivalent to a nonempty AI-exclusive set and incomplete AI coverage to a nonempty human-exclusive set. Combining the three conditions proves both directions.
\end{proof}
The result assumes conjunctive requirements and transferable dimension-wise competence. Strictly increasing within-dimension transformations preserve the threshold indicators when applied to both capability and threshold. They need not preserve distances between profiles.

\subsection{Requirement granularity}
Suppose a coarse requirement is satisfied by a system exactly when it satisfies every constituent fine requirement. For a partition of fine requirements into nonempty coarse groups, standalone coverage is unchanged by aggregation, whereas union coverage at the coarse level implies union coverage at the fine level. Thus $S_{\rm coarse}\leq S_{\rm fine}$. This follows by assigning every constituent of each covered coarse group to a system competent on the whole group. Feasibility need not be monotone: finer assignments may incur additional coordination costs. If every feasible coarse assignment can be transferred to a competent fine assignment within the fine budget, then $S_{\rm coarse}F_{\rm coarse}\leq S_{\rm fine}F_{\rm fine}$. These are conditional consequences of the specified aggregation and cost rules.
\subsection{Coordination feasibility}
Let $\mathcal A_c(t)$ be the set of assignments $\rho:\{1,\ldots,m\}\to\{H,A\}$ satisfying $q_{\rho(i),i}(t)=1$ for every $i$. For nonnegative routing cost $\kappa(\rho,t)$ and finite nonnegative budget $b(t)$, define
\begin{equation}
 k^*(t)=\min_{\rho\in\mathcal A_c(t)}\kappa(\rho,t),\qquad F(t)=\mathbf{1}[k^*(t)\le b(t)],
\end{equation}
where the minimum of the empty set is $+\infty$. The same assignment must satisfy both competence and budget. Feasible structural complementarity is $SF$. Here competence is assessed under the intended execution conditions; the assignment must preserve competence during integration. The model assumes a known task and an available competent assignment, not an implementable method for identifying one under uncertainty. It describes attainable binary improvement, not realized success. A successful implementation of such an assignment yields binary synergy when neither standalone system has complete coverage and standalone success requires coverage. Shared deficits preclude success only in this restricted model; interaction may generate new capabilities or solutions outside it.

The five coordination categories (metacognitive, representational, verification, integration and communication costs) are candidate explanatory variables. An additive cost model requires common units and nonoverlapping accounting; neither additivity nor monotonic dependence on capability distance is assumed. With fixed real-valued utility $U$ and a finite nonempty feasible set $\mathcal A(b)$ including a fallback, the optimal attainable utility $V(b)=\max_{\rho\in\mathcal A(b)}U(\rho)$ is nondecreasing in $b$ if feasible sets are nested. This follows directly from set inclusion. It does not imply monotonic realized performance.

\subsection{Realized performance}
For comparable integrable higher-is-better performance outcomes $P_H,P_A,P_{HA}$ under specified task and resource conditions, define $\Delta_H=P_{HA}-P_H$ and $G=P_{HA}-\max(P_H,P_A)$. Then
\begin{equation}\label{eq:augmentation-decomposition}
\Delta_H=G+\max(0,P_A-P_H).
\end{equation}
We define the \emph{Additional Intelligence} contributed by $A$ to $H$ on a specified task distribution as the signed human-relative measure
\begin{equation}\label{eq:additional-intelligence}
\mathrm{AI}_{A\mid H}=\mathbb E[\Delta_H]=\mathbb E[P_{HA}-P_H].
\end{equation}
By \eqref{eq:augmentation-decomposition}, $\mathrm{AI}_{A\mid H}$ exceeds the expected synergy $\mathbb E[G]$ by $\mathbb E[\max(0,P_A-P_H)]\ge0$. Strict complementarity, a positive gain relative to the better standalone comparator, is therefore a stronger condition, and feasible structural complementarity ($SF=1$) is one mechanism that can produce it. $\mathrm{AI}_{A\mid H}$ is a descriptive contrast, not automatically a causal effect.

For binary standalone outcomes, write $M=\max(C_H,C_A)$. Since $0\le SF\le S\le 1-M$, the expected feasible structural gain cannot exceed $1-\mathbb E[M]$. In the binary model, the gap between perfect performance and the better population-level standalone performance decomposes as
\begin{equation}\label{eq:selection-gap}
1-\max(\mathbb E[C_H],\mathbb E[C_A])
=\bigl(\mathbb E[M]-\max(\mathbb E[C_H],\mathbb E[C_A])\bigr)
+\bigl(1-\mathbb E[M]\bigr).
\end{equation}
The first term is the ideal selection gain; the second is the remaining gap beyond selection. This is a binary translation of the distinction in \cite{hemmer2025}. The bound concerns structural opportunity, not actual collaborative gains.

Under the additional deterministic assumptions that standalone competence equals standalone success and every team success requires a feasible assignment, let $X_{HA}\in\{0,1\}$ denote realized team success. Then $X_{HA}\le F$ and $F\le C_{\cup}$, so
\begin{equation}\label{eq:necessary-bound}
 X_{HA}(1-M)\le SF,\qquad
 \Pr(X_{HA}=1,M=0)\le\mathbb E[SF]\le\Pr(M=0).
\end{equation}
This is a necessary bound, not a sufficient condition for realized success. A success beyond both standalone systems when independently measured $SF=0$ challenges at least one model assumption. Requirements and budgets must be specified independently of the observed team outcome. For jointly defined binary standalone outcomes with marginal success probabilities $p_H,p_A$, the sharp Fr\'echet--Hoeffding event bounds \cite{nelsen2006} give
\begin{equation}\label{eq:frechet}
 \max(p_H,p_A)\le \Pr(X_H=1\text{ or }X_A=1)\le\min(1,p_H+p_A).
\end{equation}
Marginal rates therefore do not determine oracle selection potential.

For graded performance, zero performance on failure and positive performance on success do not imply that positive synergy requires both standalone systems to fail: competent systems can have graded scores $0.6,0.7,0.9$ for human, AI and team respectively. Positive augmentation does not require synergy. For a common task distribution, distinguish $G_{\rm task}=\mathbb E[G]$ from $G_{\rm pop}=\mathbb E[P_{HA}]-\max(\mathbb E[P_H],\mathbb E[P_A])$. The maximum identity gives
\begin{equation}\label{eq:max-identity}
G_{\rm pop}-G_{\rm task}=\tfrac12\left(\mathbb E|P_H-P_A|-|\mathbb E(P_H-P_A)|\right)\ge0.
\end{equation}
Equality holds if and only if the difference has a constant weak sign almost surely: writing $D=P_H-P_A=D^+-D^-$, the gap equals $\min(\mathbb E[D^+],\mathbb E[D^-])$, which vanishes precisely when one nonnegative part vanishes almost surely. For stochastic outcomes the taskwise comparator must be specified: a maximum of realized outcomes is an oracle benchmark, not necessarily an implementable decision rule. Comparisons of conditional expected outcomes instead require estimation of those expectations.

\subsection{Scope and testable questions}
For bounded losses under the assumptions of the cited model, with $P=-L$, positive population synergy is the expected-loss complementarity criterion of \cite{donahue2022}. Our restricted assignment model permits gains beyond both standalone outcomes when integration succeeds.

For jointly specified binary outcomes $X_H,X_A,X_{HA}$, let $M_X=\max(X_H,X_A)$. An exact accounting identity is
\begin{align}
G_{\rm pop}={}&\mathbb E[M_X]-\max(\mathbb E[X_H],\mathbb E[X_A])\nonumber\\
&+\Pr(X_{HA}=1,M_X=0)-\Pr(X_{HA}=0,M_X=1).
\end{align}
This follows by taking expectations of $X_{HA}-M_X$ and adding the oracle selection gain. It separates gains beyond selection from lost standalone successes, without identifying their causes. Hemmer et al.\ \cite{hemmer2025}, Eqs.~(5)--(8), already distinguish selection and collaborative potential and realized effects; this accounting is not claimed as novel. Joint outcome probabilities require a specified coupling and cannot generally be recovered from marginal success rates alone.

The binary model establishes conditions for attainable feasibility-based synergy, not universal augmentation. Monotonic routing-demand predictions do not follow: once coverage and feasibility hold, binary gain is already one. Even strictly increasing routing demand can leave binary gain unchanged. Profile distance alone cannot determine coverage: profiles $(0.8,0.2),(0.2,0.8)$ and $(0.9,0.9),(0.3,0.3)$ have equal weighted absolute distance with weights $d_1=d_2=0.5$, \[\operatorname{dist}(H,A)=\sum_i d_i|\phi_{H,i}-\phi_{A,i}|=0.6.\] They also have equal Euclidean distance, but at thresholds $(0.5,0.5)$ only the first pair has structural complementarity.  Even strictly increasing transformations that preserve all competence indicators can change the profile distance: squaring the first coordinate and its threshold in the second example changes the distance to $0.48$. Ordinal-scale robustness therefore does not extend to metric predictions.

An empirical question is whether independently measured requirements, capabilities and coordination variables improve held-out prediction of team outcomes beyond standalone performance and task/resource baselines. Such improvement would not itself establish causality. The biological interpretation of the constructs, measurement reliability, resource matching and independent human learning, safety and agency require separate evidence. 

\section{Identification results}
Consider three hypothetical tasks with two requirements and identical standalone outcomes $(C_H,C_A)=(0,0)$. In the first, competence profiles are $(1,0)$ and $(0,1)$ and the competent assignment costs one unit with budget one. In the second, the same profiles and cost apply but the budget is zero. In the third, both profiles are $(1,0)$. All three have collaborative potential one in the outcome-level binary accounting; their feasible structural opportunities are respectively one, zero and zero. Hence even paired standalone outcomes do not identify feasible structural opportunity. This is a constructed nonidentification example, not empirical evidence. It does not establish that the assignment model is preferable to other task-allocation models.

\begin{proposition}[Sharp bounds from standalone outcomes]
Let $p_{ab}=\Pr(C_H=a,C_A=b)$ for $a,b\in\{0,1\}$. Over the unrestricted task mixtures admitted by the binary requirement-assignment model, conditional on this joint distribution alone, the identified set for $\theta=\mathbb E[SF]$ is $[0,p_{00}]$.
\end{proposition}
\begin{proof}
Necessity follows from $0\le SF\le 1-M$. For sufficiency, use two requirements, budget one, and cost one for mixed assignments and zero otherwise. For outcomes $(1,1),(1,0),(0,1)$ use respective pairs of competence profiles $((1,1),(1,1))$, $((1,1),(1,0))$, and $((1,0),(1,1))$, with probabilities $p_{11},p_{10},p_{01}$. Each has $SF=0$. For outcomes $(0,0)$ use $((1,0),(0,1))$ with probability $\lambda p_{00}$ and $((1,0),(1,0))$ with probability $(1-\lambda)p_{00}$, for $\lambda\in[0,1]$. The former has $SF=1$ and the latter $SF=0$. The joint distribution is unchanged and $\theta=\lambda p_{00}$. If $p_{00}=0$, necessity already gives the singleton zero. Thus every point in the interval is attained.
\end{proof}
This is identification uncertainty, not sampling uncertainty. The result concerns standalone outcomes alone; measured competencies, restrictions on task mixtures, or realized team outcomes under the execution assumptions of Section~\ref{sec:framework} may narrow the interval. It does not cover stochastic competence or interaction-generated capabilities. The construction is a model-specific deduction, not a new general method of partial identification \cite{manski2005}. The methodological implication is that outcome comparisons alone cannot distinguish missing competence from infeasible integration within this model. Requirement-level competence and integration constraints must be measured independently if these explanations are to be distinguished. Whether such measurements improve prediction beyond simpler outcome-based models remains untested. 

\begin{proposition}[Sharp bounds including realized team outcomes]
Under the deterministic standalone execution assumptions of Section~\ref{sec:framework}, let $r=\Pr(C_H=C_A=0,X_{HA}=1)$. Given any joint distribution of $(C_H,C_A,X_{HA})$, the identified set for $\theta$ over unrestricted task mixtures is $[r,p_{00}]$.
\end{proposition}
\begin{proof}
Necessity follows from $X_{HA}(1-M)\le SF\le 1-M$. Use the two-requirement construction above with the same costs and budget. For each standalone pair other than $(0,0)$, use its previous profile and assign realized success according to the specified joint distribution. These profiles have feasible assignments and $SF=0$. For the mass $r$ of joint standalone failures with team success, use complementary profiles and successful execution. Of the remaining mass $p_{00}-r$, assign a fraction $\lambda\in[0,1]$ complementary profiles with unsuccessful execution and the remainder shared-deficit profiles with unsuccessful execution. This preserves all three observed outcomes and gives $\theta=r+\lambda(p_{00}-r)$. The construction also covers the degenerate case $r=p_{00}$.
\end{proof}
In particular, every joint binary outcome distribution is compatible with the model when latent competence and execution are unrestricted. This is a limitation of observational testing, not a contradiction of the necessary restriction with independently measured feasibility. The model cannot be rejected by the three outcomes alone. Its empirical content requires restrictions or measurements specified independently of those outcomes. 

The bounds also give a decision criterion for measurement design. For a prespecified feasibility threshold $\tau$, the observed joint distribution establishes $\theta\geq\tau$ if $r\geq\tau$, and rules it out if $p_{00}<\tau$. If $r<\tau\leq p_{00}$, neither conclusion is identified without further restrictions or measurements. This is a direct consequence of the sharp bounds, not an additional identification theorem. For illustration, substituting the empirical chess frequencies gives $[20/3000,1048/3000]$, or approximately $[0.0067,0.3493]$. This is a plug-in interval under the model assumptions, not a confidence interval or evidence that the chess tasks satisfy those assumptions. Its width illustrates why measuring feasibility independently could matter even when paired performance outcomes are available.

\subsection{Execution reliability and stochastic standalone failure}\label{sec:execution-reliability}
Write $Y=X_{HA}$. Suppose $\Pr(Y=1\mid SF=1)\geq\eta_0$, where $0<\eta_0\leq1$ is independently justified and the restriction is vacuous at $\theta=0$. Under deterministic standalone execution, $r=\Pr(Y=1,SF=1)$, so $\eta_0\theta\leq r\leq\theta$. The sharp interval is $[r,\min(p_{00},r/\eta_0)]$: the preceding construction attains every point satisfying the reliability restriction.

\begin{proposition}[Stochastic standalone execution]\label{prop:stochastic}
Suppose standalone success requires competence, $X_s\leq C_s$; team success may occur outside the modeled feasible assignments. Let $W=\mathbf1[X_H=X_A=0]$, $p_W=\Pr(W=1)$ and $r_o=\Pr(W=1,Y=1)$. Assume $\Pr(W=1,Y=1,SF=0)\leq\varepsilon_{\rm amb}$ and the reliability restriction above. Over unrestricted latent mixtures the sharp identified set is
\[
[\max(0,r_o-\varepsilon_{\rm amb}),\ \min(p_W,r_o/\eta_0)].
\]
\end{proposition}
\begin{proof}
Since $SF=1$ requires $C_H=C_A=0$ and $X_s\leq C_s$, $SF\leq W$. Write $a=\Pr(Y=1,SF=1)$ and $r_o=a+b$ with $0\leq b\leq\varepsilon_{\rm amb}$. Necessity follows from $\eta_0\theta\leq a\leq\theta$, $a\leq r_o$ and $\theta\leq p_W$. For sufficiency choose $a$ between $\max(0,r_o-\varepsilon_{\rm amb},\eta_0\theta,\theta-(p_W-r_o))$ and $\min(\theta,r_o)$. The displayed bounds ensure this interval is nonempty. Assign mass $a$ of the observed joint-failure successes and mass $\theta-a$ of joint-failure nonsuccesses to complementary profiles with feasible assignments. Assign all remaining observations to both-competent profiles with feasible assignments, permitting arbitrary execution failures. This preserves the full observed outcome distribution, attains $\theta$, and satisfies both restrictions. The construction also covers $\theta=0$.
\end{proof}
Successful guessing, solutions outside the modeled requirements, or execution failures by competent systems can produce observed rescues without structural complementarity. Thus the observed rescue frequency is not a structural lower bound without restrictions on this ambiguity. With the chess frequencies $p_W=1048/3000$ and $r_o=20/3000$, setting $\varepsilon_{\rm amb}=0$ and $\eta_0=0.25$ yields a plug-in interval of $0.67$--$2.67\%$; allowing $\varepsilon_{\rm amb}\geq20/3000$ reduces its lower endpoint to zero. These are sensitivity scenarios, not measured restrictions or sampling intervals.

\section{Empirical chess analysis}
\label{sec:evidence}
\subsection{Exploratory secondary analysis}\label{sec:chess}
\begin{figure}[t]
\centering
\includegraphics[width=.95\linewidth]{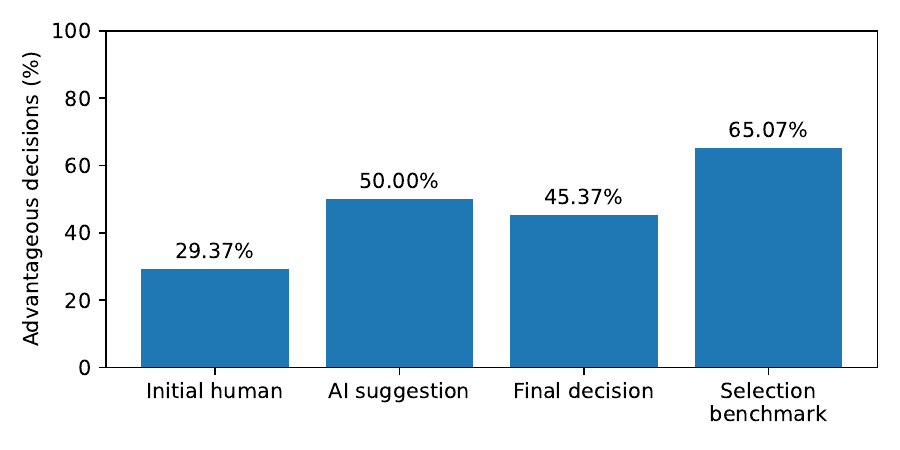}
\caption{Descriptive success rates on the 3,000 recorded chess trials. ``Initial human'' denotes the pre-advice decision. The selection benchmark retrospectively chooses an advantageous initial alternative whenever one exists; it is not a deployable policy.}
\label{fig:performance}
\end{figure}

Our exploratory secondary analysis uses the public chess decision dataset of Chong et al.\ \cite{chong2023}. The 100 participants each completed 30 main trials under opposing schedules of AI suggestion quality. Pre-advice and final advantageous moves were identified by recorded positive feedback; AI suggestion quality was reconstructed from the experimental rank variable. This benchmark is the manipulated suggestion policy, not unrestricted engine performance. The original study investigated confidence and advice adoption \cite{chong2022}.
\begin{table}[tbp]
\centering
\caption{Paired pre-advice human and AI suggestion outcomes and final advantageous decisions.}
\label{tab:paired-outcomes}
\begin{tabular}{rrrr}\hline
Pre-advice & AI & Trials & Final successes\\\hline
0&0&1048&20\\0&1&1071&599\\1&0&452&319\\1&1&429&423\\\hline
\end{tabular}
\end{table}
Pre-advice human, AI suggestion and final performance were 29.37\%, 50.00\% and 45.37\%, respectively (Table~\ref{tab:paired-outcomes}, Figure~\ref{fig:performance}). Additional Intelligence (human-relative augmentation) was 16.00 percentage points, whereas aggregate strict gain was $-4.63$ percentage points. The retrospective selection benchmark was 65.07\%; 20 final successes occurred when neither the pre-advice decision nor the AI suggestion was advantageous, and 611 failures occurred despite an available advantageous alternative. These are paired descriptive comparisons, not causal estimates of assistance versus an unaided control.
Following Table~1 and Section~3 of the data descriptor \cite{chong2023}, we coded positive feedback (5 rather than $-5$) as advantageous and AI rank 1 rather than 7 as advantageous. All observed feedback and rank values belonged to these pairs. No disagreement between final feedback and AI rank occurred when the final move matched the suggestion. The taskwise oracle-relative gain is $-19.70$ percentage points. The dataset does not measure the full capability battery or coordination costs.
\paragraph{Participant variation and uncertainty.} Of 100 participants, 93 improved, four were unchanged and three declined. Mean gain was 16.00 percentage points; median gain was 16.67 points (interquartile range 6.67--23.33). A percentile bootstrap of 20,000 participant resamples, stratified by experimental condition, yielded a 95\% interval of 14.13--17.93 points for mean gain. This accounts for repeated trials within participants, conditional on the observed tasks, not generalization to new tasks or causal effects.
\begin{table}[tbp]\centering
\caption{Correction and loss accounting across 3,000 trials. Intervals are participant-stratified bootstrap percentiles.}
\label{tab:corrections}
\begin{tabular}{lrrr}\hline
Outcome & Count & Percentage points & 95\% interval\\\hline
Corrections & 619 & 20.63 & 18.70--22.60\\
Lost correct decisions & 139 & 4.63 & 3.80--5.53\\
Net gain & 480 & 16.00 & 14.13--17.93\\\hline
\end{tabular}
\end{table}
\begin{table}[tbp]\centering
\caption{Accuracy and strict gain by condition and block (percent or percentage points). Strict gain is final accuracy minus the larger of pre-advice and advice accuracy. Intervals are percentiles from 20,000 participant bootstrap resamples, recalculating the maximum comparator in each resample.}
\label{tab:blocks}
\begin{tabular}{lrrrrrr}\hline
Condition, block & $n$ & Pre-advice & Advice & Final & Strict gain & 95\% interval\\\hline
1, early & 1000 & 32.1 & 80 & 60.5 & $-19.5$ & $[-23.8,\,-15.7]$\\
1, late  &  500 & 24.0 & 20 & 26.8 & $2.8$   & $[-0.8,\,6.0]$\\
2, early & 1000 & 32.5 & 20 & 36.1 & $3.6$   & $[1.9,\,5.3]$\\
2, late  &  500 & 23.0 & 80 & 52.2 & $-27.8$ & $[-33.6,\,-22.2]$\\\hline
\end{tabular}
\end{table}
\paragraph{Advice regimes.} Each condition comprised 50 participants completing 20 early and 10 late trials (Table~\ref{tab:blocks}). The opposing advice schedules yield the pooled 50\% benchmark by design. Final accuracy falls well below high-quality advice but exceeds both observed comparators when advice quality is low. In the low-quality blocks, advice accuracy is fixed by design at 20\%, below pre-advice accuracy, so the better standalone comparator is the pre-advice decision and strict gain coincides with human-relative gain. When the AI suggestion is the weaker comparator, any augmentation therefore counts as strict complementarity. Both low-quality blocks have positive point estimates, but only condition 2 early has a pointwise interval excluding zero. Because the maximum comparator is non-smooth, percentile intervals should be read cautiously where the two comparators are close, as in condition 1 late (24.0\% versus 20\%).

The block-weighted best comparator is 54.83\%, versus 50.00\% pooled. Thus block-weighted strict gain is $-9.47$ points versus $-4.63$ pooled, an aggregation gap of 4.83 points, as implied by \eqref{eq:max-identity}. The sign of strict synergy in this design is therefore a property of the advice schedule rather than of human--AI interaction in general. Block contrasts are descriptive because order, experience and task characteristics may also differ. Pre-advice accuracy declines in both late blocks; task difficulty, fatigue and anticipatory reliance are possible explanations. The 20 distinct early and 10 distinct late board positions do not overlap, so puzzle fixed effects cannot separately identify a block effect. Response times are unavailable. Participants expected advice, so pre-advice performance is not an independent unaided control.

\section{Falsifiable hypotheses and measurement requirements}
\label{sec:hypotheses}
The following prospective studies have not been conducted here. Define task requirements, capability measurements, resource limits, primary outcomes and meaningful effect margins before observing confirmatory outcomes. The six capability families are candidate measures, not an established independent or exhaustive basis. Assess reliability and construct validity separately for each measure; calibration, discrimination and accuracy are distinct. Measure coordination time and errors separately unless a justified common utility scale is available.
\paragraph{Grounding.} Test whether access to relevant measurements reduces factual errors and whether active observation or intervention provides additional benefit on tasks requiring it. Cross information access with task type, control model and resource differences where feasible, and distinguish false assertions from abstentions. Estimate the interaction with prespecified meaningful margins; an imprecise null does not demonstrate equivalence.
\paragraph{Memory.} Compare AI answer exposure, AI-supported retrieval practice, unaided retrieval practice and unaided restudy under matched learning materials and exposure time. Use separate immediate and delayed item sets or counterbalance testing effects. The primary outcome is delayed unaided retention; compare AI-supported retrieval with both passive assistance and unaided retrieval. A relative advantage over passive assistance alone does not establish a benefit over unaided learning.
\paragraph{Uncertainty.} Randomize no display, aggregate reliability, instance-level calibrated uncertainty and a forcing-function comparator. On initial disagreements, measure adoption of correct advice and rejection of incorrect advice separately. Require a meaningful reduction in inappropriate reliance and prespecified noninferiority margins for accuracy and time. Calibrate uncertainty on independent data and evaluate across error regimes. Report all endpoints, not just favorable ones.
\paragraph{Structural prediction.} Demand-weighted distance is retained as a competing predictor, not a sufficient structural criterion. Compare nested models of the same collaborative outcome: standalone performance (Model~0); additional paired-error, information-asymmetry and domain-expertise measures (Model~1); and independently measured requirements, coverage and coordination constraints (Model~2). Include a distance-only extension and a simpler task-specific alternative. Specify task decomposition, transfer interfaces and budgets prospectively; estimate competence on independent calibration tasks. Do not use realized coordination costs from the target outcome as prospective predictors. Estimate predictors without test outcomes, use identical grouped held-out tasks and tuning budgets, and prespecify a meaningful improvement in prediction loss. A positive incremental result supports predictive utility, not causal identification. An uncertainty interval wholly above the prespecified meaningful improvement supports predictive utility; an interval wholly below it challenges meaningful improvement; overlap is inconclusive. Report distance-based and structural predictions separately.
\paragraph{Illustrative measurement protocol.} In a chess task of the kind analyzed in Section~\ref{sec:chess}, decompose each puzzle into requirements such as identifying the decisive tactical motif and calculating the forcing line to a specified depth. Measure human and AI competence on each requirement separately using held-out calibration puzzles, scoring motif identification and calculation as distinct items. Specify the transfer interface, for example communication of the motif or of the line, and a time budget. Estimate $\eta_0$ from forced-assignment trials in which participants must execute an assignment independently measured as competent, such as calculating the line after receiving the AI's identified motif. Estimate an upper bound $\gamma$ on $\Pr(Y=1\mid W=1,SF=0)$ from calibration trials in which measured competence excludes complementarity; then $\varepsilon_{\rm amb}\le\gamma\,p_W$. Random choice among $k$ plausible candidate moves gives $1/k$ as a floor, not a ceiling, for $\gamma$. These measured restrictions replace the sensitivity values in Section~\ref{sec:execution-reliability}. The decomposition itself is hypothetical and requires validation.
\paragraph{Reporting.} Register protocols, sample-size justification, exclusions, estimands, margins and analysis plans before confirmatory data collection. Report effect estimates with uncertainty, measurement reliability, missingness, all specified comparisons and negative results. A pilot may establish feasibility but cannot independently confirm a hypothesis developed from it.
\section{Responsible augmentation and human development}
Human-relative improvement and strict complementarity describe performance, not the acceptability of an interaction policy. A policy may improve mean performance while increasing severe losses or diminishing independent human capability. Risk management therefore requires explicit objectives and constraints, as well as responsibilities throughout the system lifecycle \cite{nist2023}.

\subsection{Risk and verification}
Let $L_\pi$ be loss under policy $\pi$. Expected loss and the probability $\Pr(L_\pi\geq \ell)$ of exceeding a specified severity threshold are distinct criteria. For example, a hypothetical policy with loss 100 with probability 0.01 and zero otherwise has lower expected loss than a constant loss of 2, but a greater probability of loss exceeding 50. Neither criterion alone establishes acceptability. Population averages may also conceal harm within particular groups. For example, a hypothetical policy that improves accuracy by 0.10 for 90 percent of users but reduces it by 0.20 for the remaining 10 percent has an average improvement of 0.07. Group-specific risk and benefit criteria should therefore be specified where justified, with uncertainty and sample adequacy reported.
For binary decisions with initial accuracy $a_0$, conditional correction probability $\alpha=\Pr(C_{\rm final}=1\mid C_{\rm initial}=0)$, conditional corruption probability $\beta=\Pr(C_{\rm final}=0\mid C_{\rm initial}=1)$, constant correct-versus-incorrect utility difference $v>0$, and verification cost $c$, the expected net utility change is
\begin{equation}\label{eq:net-utility}
\Delta U=v[(1-a_0)\alpha-a_0\beta]-c=v\,\mathrm{AI}_{A\mid H}-c,
\end{equation}
since for binary outcomes $(1-a_0)\alpha-a_0\beta=\mathbb E[\Delta_H]$. Positive net utility therefore requires $\mathrm{AI}_{A\mid H}>c/v$. In the chess data, $\alpha=619/2119$, $\beta=139/881$ and $a_0=881/3000$ give $\mathrm{AI}_{A\mid H}=0.160$, so under the fixed-utility assumptions positive net utility requires $c/v<0.160$. This identity assumes comparable decisions and fixed utilities; it does not establish the effectiveness of verification interventions. In a study of 199 participants, cognitive forcing interventions reduced overreliance relative to simple explanation interfaces, but subjective ratings and benefits differed across designs and participants \cite{bucinca2021}. The experiment concerned a single non-critical decision task; generalization to other settings requires testing. Verification should therefore be evaluated against a comparator using correction, corruption, time and burden, rather than presumed beneficial.

\subsection{Agency and accountability}\label{sec:agency}
Formal decision authority should be distinguished from the practical ability to understand limitations, decline assistance, intervene and redirect behavior. Candidate evaluation criteria include effective override, access to relevant information and documented responsibility. These criteria are proposed operational indicators, not a validated measurement scale. Governance responsibilities extend beyond the final operator \cite{nist2023}. The NIST framework (Table 1, Govern 2 and 3.2) assigns organizational importance to documented responsibilities, training, leadership accountability and oversight roles. This is guidance, not evidence that oversight is effective. A proposed test of practical control is whether users can detect a consequential error, decline a recommendation and obtain a safe alternative within the available time and resources. Responsibility should be allocated prospectively across design, integration, deployment and operation; this is not a determination of legal liability.

\subsection{Developmental outcomes}
Immediate assisted performance is distinct from subsequent unaided performance. In a high-school mathematics experiment, unrestricted generative AI assistance improved practice performance but reduced subsequent unaided examination performance; a safeguarded tutor mitigated the negative examination effect without establishing a positive effect \cite{bastani2025}. These findings concern a particular educational intervention and do not establish permanent skill loss.
For a specified intervention $Z$, a candidate developmental estimand is $\tau_H(T)=\mathbb E[P_H(T;Z=1)-P_H(T;Z=0)]$, with comparable unaided assessments and an appropriate causal design. Immediate augmentation does not determine the sign of this estimand.

\subsection{Constrained interaction policies}\label{sec:constrained}
A proposed normative formulation is
\begin{equation}\label{eq:constrained}
\max_{\pi\in\Pi_{\rm agency}} \mathbb E[U(\pi)]\quad\text{subject to}\quad \operatorname{Risk}(\pi)\leq\varepsilon_{\rm risk},\ K(\pi)\leq b,\ \tau_H(T;\pi)\geq-\delta.
\end{equation}
Here risk, cost, developmental tolerance and agency requirements must be specified for the application independently of observed favorable outcomes. The feasible set may be empty. An unaided or alternative non-AI policy should be included among the comparators where practicable; it need not itself satisfy every constraint. If no policy is demonstrably acceptable, the proposed decision rule is to defer deployment or redesign the task, rather than silently relax a safety threshold. Uncertain risk and developmental estimates require prospective decision criteria; failure to detect harm does not establish noninferiority.

These constraints make the standard proposed in the introduction precise.
\begin{definition}[Additional Intelligence standard]\label{def:ai-standard}
Fix in advance a task distribution, an unaided human comparator $P_H$, a meaningful margin $m>0$, and the tolerances $\varepsilon_{\rm risk}$, $b$ and $\delta$ in \eqref{eq:constrained}. Let $\mathrm{AI}_{A\mid H}(\pi)$ denote \eqref{eq:additional-intelligence} when the human works with $A$ under interaction policy $\pi$. Then $\pi$ meets the Additional Intelligence standard if $\pi\in\Pi_{\rm agency}$, $\mathrm{AI}_{A\mid H}(\pi)\ge m$, and the constraints in \eqref{eq:constrained} hold.
\end{definition}
Here $\Pi_{\rm agency}$ is the set of policies satisfying the agency criteria of Section~\ref{sec:agency}: effective override, access to relevant information and documented responsibility. Meeting the standard is an evidential claim: the lower uncertainty bound for $\mathrm{AI}_{A\mid H}(\pi)$ must be at least $m$, and each constraint must be supported by prespecified evidence rather than merely unrefuted. In the chess data, the lower bootstrap limit of 0.1413 (14.13 percentage points) would satisfy the performance condition for any prespecified margin $m\le0.1413$. However, the comparator is a pre-advice decision rather than an unaided control, and risk, agency and subsequent unaided capability were not measured, so the standard is not established. Longitudinal human--AI co-development remains an open empirical question.
\section{Limitations and conclusion}
\subsection{Limitations}
The model assumes binary conjunctive competence and independently specified requirements; the first two identification propositions equate competence and standalone success. Latent feasibility and execution restrictions were not measured in the chess experiment. Advice quality was experimentally manipulated, and pre-advice decisions are not an independent unaided control. The secondary analysis is descriptive and its intervals condition on observed tasks. The prospective structural prediction hypothesis remains untested.
\subsection{Conclusion}
The results distinguish augmentation from the mechanism that produces it. Human-relative gains can arise through selection, integration or other changes in execution. The restricted assignment model separates these explanations only when requirements, competence and feasibility are independently measured. Its unrestricted latent mixtures cannot be rejected using the three binary outcomes alone. Reliability and ambiguity restrictions provide a route to more informative inference, but their empirical justification remains essential.

The chess analysis demonstrates substantial descriptive Additional Intelligence alongside missed opportunities and lost correct decisions, and shows that the sign of strict complementarity depends on the advice schedule. The controlled advice benchmark is not an estimate of general AI competence. Neither the experiment nor the diagnostic models in the appendix establish the structural mechanism. Prospective evaluation should compare independently measured structural predictors against simpler outcome-based alternatives and assess risk, agency and later unaided performance separately.

Artificial intelligence earns the name Additional Intelligence only where it meets the standard of Definition~\ref{def:ai-standard}: a measured human-relative gain, achieved without unacceptable risk, loss of agency or decline in subsequent unaided capability. This is a human-centered functional standard, not a claim of equal intelligence or inevitable superiority. Complementarity is one possible mechanism for meeting it. Whether, where and for how long AI meets this standard remain empirical questions.

\appendix
\section{Exploratory diagnostic prediction}
\paragraph{Exploratory diagnostic prediction.} On 1,523 trials with discordant initial correctness, logistic models used retrospective initial human and AI correctness (O0), added trial and experimental condition terms (O1), and added lagged final feedback and confidence (O2). Confidence ratings are ordinal measurements; their use as predictors does not establish probability calibration. Standardization and fitting occurred within training folds. Five-fold evaluations separately held out participants and trial indices, not both simultaneously. O2 reduced Brier loss relative to O1 by 0.000943 and 0.002713, respectively. Conditional 95\% cluster-bootstrap intervals were $[-0.003476,0.005301]$ and $[-0.000016,0.005386]$ (5,000 resamples of fixed out-of-fold losses). Both include zero; neither accounts for refitting uncertainty or crossed participant--puzzle dependence. Code reproducing the reported values accompanies the source. Retrospective correctness and experimenter condition information make this a diagnostic comparison rather than a deployable prediction policy. Trial holdout is not prospective temporal validation.  The structural prediction hypothesis is not tested.
\begin{table}[htbp]
\centering
\caption{Out-of-fold Brier losses on 1,523 discordant trials. Lower is better. The pooled constant is an in-sample descriptive reference, not a held-out model.}
\begin{tabular}{lrr}\hline
Model & Participant holdout & Trial holdout\\\hline
Constant (pooled descriptive) & 0.239441 & 0.239441\\
O0 & 0.235387 & 0.238339\\
O1 & 0.233280 & 0.239462\\
O2 & 0.232337 & 0.236750\\\hline
\end{tabular}
\end{table}
\begin{figure}[htbp]
\centering
\includegraphics[width=.95\linewidth]{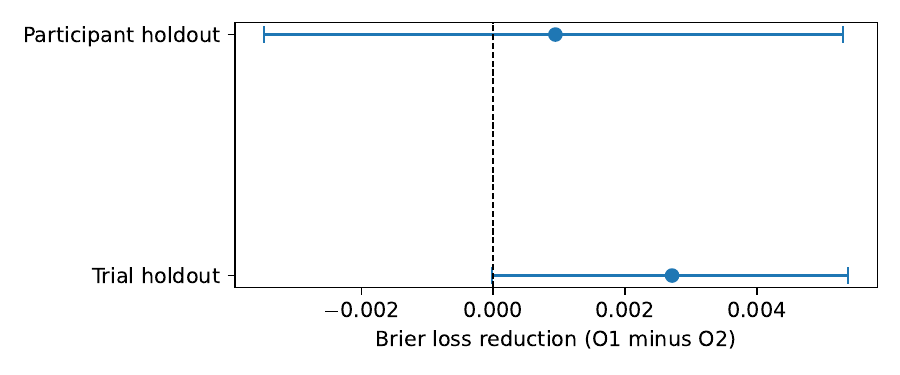}
\caption{Incremental Brier loss reduction and conditional 95\% cluster-bootstrap intervals. Both intervals include zero; neither captures refitting uncertainty or crossed dependence.}
\end{figure}

\FloatBarrier
\section*{Data and Code Availability}
The source dataset \cite{chongdataset2022} is available at \url{https://doi.org/10.17632/ng33vg479n.1} under the Creative Commons Attribution 4.0 International (CC BY 4.0) licence. Analysis scripts, recorded outputs and figure-generation code are provided as ancillary files with this arXiv submission; they download the raw participant files from the source repository and regenerate all tables and figures. Raw participant files are not redistributed.

\section*{Declaration of Generative AI Assistance}
The research question, the Additional Intelligence framing, the overall study design and the final interpretation of results originated with the author. Generative AI tools were used in a supporting role under the author's direction. ChatGPT (OpenAI, version 6.2) assisted with literature searches, exploring and checking mathematical derivations, and writing and debugging analysis code. ChatGPT and Claude (Anthropic, Claude Opus 5.5) assisted with critical review and manuscript revision. Suggestions from these tools, including proposed revisions to formal results and text, were evaluated by the author and adopted, modified or rejected. The tools did not generate or alter the experimental data. The author verified all mathematical results, re-ran all analyses on the source data, checked every citation against its original source, and takes full responsibility for the content. Generative AI tools are not listed as authors.
\bibliographystyle{unsrtnat}
\bibliography{references}
\end{document}